\documentclass[letterpaper]{article}
\usepackage[preprint]{aaai2027}
\usepackage[hyphens]{url}
\usepackage{graphicx}
\usepackage{natbib}
\usepackage{caption}
\usepackage{amsmath}
\usepackage{amssymb}
\usepackage{booktabs}
\usepackage{multirow}

\newcommand{\method}{P3O}
\newcommand{\actor}{\pi_{\theta}}
\newcommand{\behavior}{\pi_{\mathrm{old}}}
\newcommand{\evaluator}{q}
\newcommand{\stopgrad}{\operatorname{sg}}
\newcommand{\JS}{\operatorname{JS}}

\title{Policy Speaks Volumes: Persona-Profile-to-Policy Optimization \\ for Role-Playing Agents}
\author{
    Yihong Tang\textsuperscript{\rm 1,2},
    Kehai Chen\textsuperscript{\rm 1}\corresponding,
    Bang Long\textsuperscript{\rm 3},
    Xuefeng Bai\textsuperscript{\rm 1},\\
    Mingzhen Zhou\textsuperscript{\rm 3},
    Shuai Zheng\textsuperscript{\rm 3},
    Min Zhang\textsuperscript{\rm 1,2}
}
\affiliations{
    \textsuperscript{\rm 1}Harbin Institute of Technology, Shenzhen\\
    \textsuperscript{\rm 2}Shenzhen Loop Area Institute\\
    \textsuperscript{\rm 3}Shenzhen Farben Information Technology Co., Ltd.\\
    toyhom@stu.hit.edu.cn, chenkehai@hit.edu.cn
}

\begin{document}

\maketitle
\begin{abstract}
Role-playing agents simulate specified characters in open-ended dialogue, enabling more immersive and personalized human--AI interaction. To remain faithful as a conversation evolves, they must decide which parts of a character profile matter for each response. However, most existing methods either treat the profile as static conditioning or optimize entire replies with global signals, and thus hardly explicitly learn which profile details matter or how the reply should adequately express them. We introduce Persona-Profile-to-Policy Optimization (P3O), an on-policy framework that converts fine-grained profile cues available during training into a policy improvement signal. Specifically, the actor generates a reply from the complete profile, while a frozen privileged evaluator assesses the same reply under fine-grained guidance. Furthermore, P3O combines a clipped profile advantage with coverage-residual profile weighting and multi-role attribution, focusing updates on profile cues not yet reflected in the reply and on genuine ambiguity across roles. Extensive experiments show that P3O successfully transforms profile information into policy behavior and outperforms existing methods in consistency, knowledge, and others.
\end{abstract}

\begin{links}
    \link{Code}{https://github.com/Toyhom/P3O}
\end{links}

\section{Introduction}

Role-playing agents must preserve identity, background knowledge, interpersonal stance, emotion, and linguistic style throughout open-ended interaction~\cite{ou-etal-2024-dialogbench,tang2024erabal,tang-etal-2025-rolebreak}. Recent systems learn these abilities through supervised imitation, role-aware reasoning, and policy optimization~\cite{wang2024rolellm,yu2024neeko,zhou2024characterglm,wang2025coser,tang2026characterr1,tang2026crpo}. These methods make increasingly rich character information available during training, but a complete profile is not itself a response policy: it lists facts and constraints that may matter, while the model must still decide which profile details are relevant and how they should shape the response.

\begin{figure}[t]
\centering
\includegraphics[width=\linewidth]{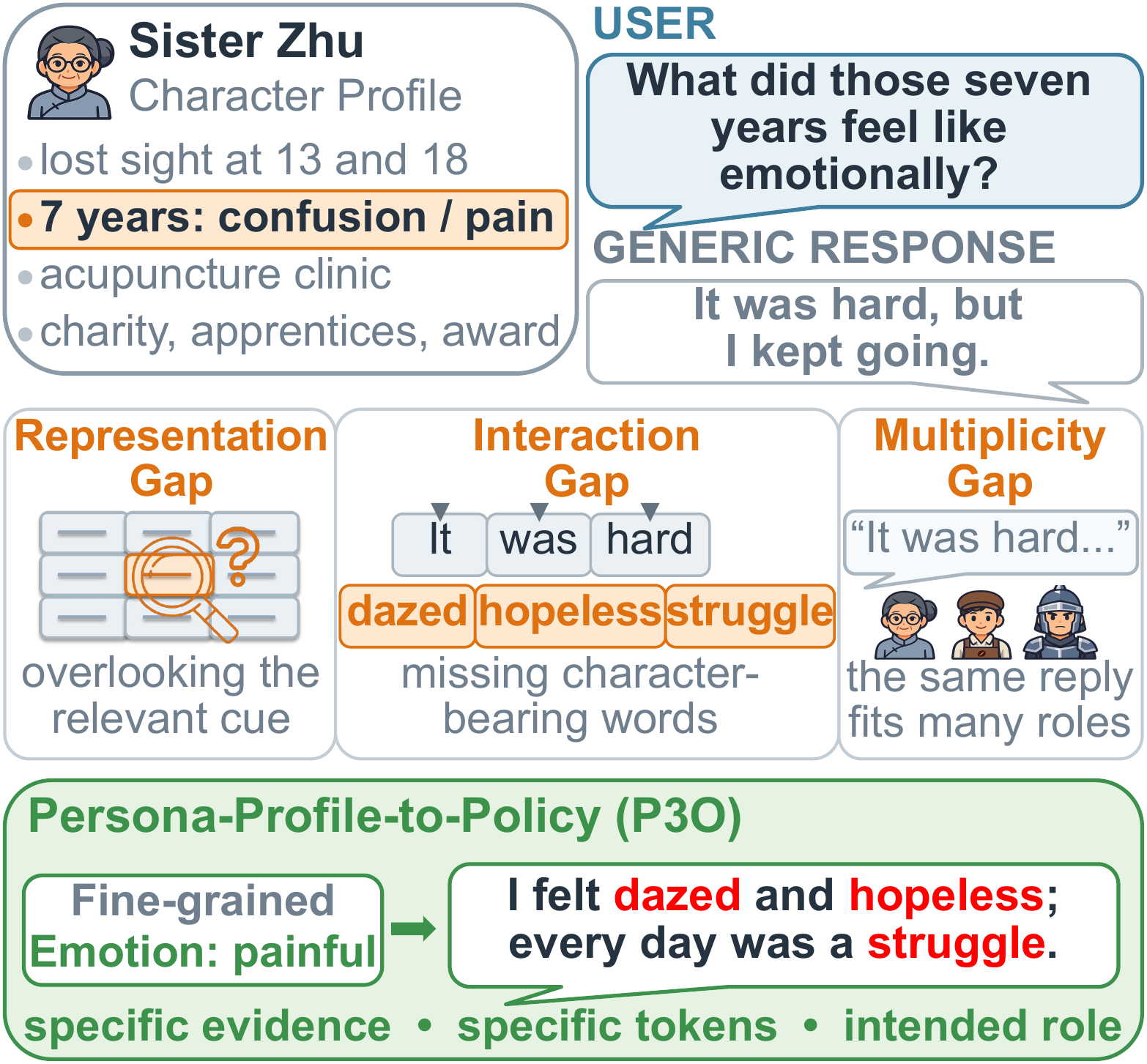}
\caption{A CharacterBench example of the profile-to-policy gap. The query depends on one sparse profile cue. The generic answer expresses little profile-specific content and is also plausible for unrelated roles. P3O uses the fine-grained cue \textit{painful} to focus the actor on role-specific wording.}
\label{fig:intro-motivation}
\end{figure}

\begin{figure}[t]
\centering
\includegraphics[width=\linewidth]{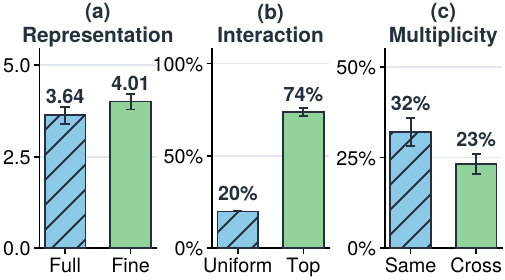}
\caption{Quantitative evidence for the three gaps on 100 CharacterBench samples using Qwen3-8B. (a) Fine-grained guidance improves the normalized CharacterJudge score. (b) The top 20\% of tokens by $|\Delta\log p|$ carry 74\% of the probability change. (c) Cross-role replies retain 73\% of the token similarity between two prompt views of the same role, indicating weak role separation. Error bars denote stratified bootstrap 95\% confidence intervals.}
\label{fig:intro-gap-quantitative}
\end{figure}

Figure~\ref{fig:intro-motivation} illustrates this gap with a CharacterBench example about Sister Zhu: among many profile facts, the query targets her painful seven-year period, yet the generic answer omits that emotion and is equally plausible for unrelated roles. 
This failure has three aspects. (1) \textbf{Representation Gap}: different dialogue contexts activate different facts, emotions, relations, or style constraints within the same fixed profile, requiring different policy changes. The profile alone specifies neither which detail matters nor how it should shape the response. (2) \textbf{Interaction Gap}: profile information affects only selected parts of a response. Most words may remain fluent and relevant even when the few words needed to express the character are missing. (3) \textbf{Multiplicity Gap}: locally plausible wording may fit several characters. A positive profile alone cannot expose role confusion, while indiscriminate negative repulsion may suppress useful wording. The policy must distinguish expressions that identify the intended role.
Figure~\ref{fig:intro-gap-quantitative} further shows that fine-grained guidance improves role fidelity through localized token changes, while replies from different roles remain substantially similar. Furthermore, these empirical gaps stem from fundamental profile-to-policy nonidentifiability in observational training, and the exact minimax tightness proof is provided in the supplementary material.

To this end, we propose \textbf{Persona-Profile-to-Policy Optimization (P3O)}, an on-policy framework that trains a complete-profile actor with fine-grained guidance available only during training. The actor generates the trajectory, while a frozen privileged evaluator receives the same profile and dialogue together with the fine-grained guidance and scores the same tokens at every prefix. This supplies a dense policy signal without using an independently generated response as the target.

P3O instantiates this framework through corresponding mechanisms. (1) \textbf{Fine-Grained Alignment} (FGA) asks the actor to identify the relevant profile detail, while a type-specific evaluator scores the same trajectory using fine-grained guidance. Their log-probability difference becomes a clipped profile advantage. (2) \textbf{Coverage-Residual Profile Weighting} (PW) increases the weight only of tokens that are sensitive to the fine-grained cue and not yet covered by the actor. (3) \textbf{Multi-Role Attribution Regularization} (RC) uses profile-swapped policies to find tokens that also fit other roles, then aligns those tokens only with the target role.

Our contributions are threefold:
\begin{itemize}
    \item To the best of our knowledge, we are the first to formulate role-playing as token-level Persona-Profile-to-Policy Optimization, making explicit how a static profile should induce character-specific policy changes.
    \item Under the P3O framework, we propose the synergistic operation of Fine-Grained Alignment, Coverage-Residual Profile Weighting, and Multi-Role Attribution Regularization. These methods alleviate the gaps of Representation, Interaction, and Multiplicity.
    \item Extensive experiments illustrate that P3O significantly enhances the character consistency, character knowledge and robustness of role-playing agents by transforming profile information into policy behavior.
\end{itemize}

\section{Related Work}

\subsection{Role-Playing Agents}

Personalized dialogue models select relevant persona sentences~\cite{majumder-etal-2020-like}, model mutual persona perception~\cite{liu-etal-2020-impress}, or learn latent persona representations~\cite{tang-etal-2023-enhancing-personalized,tang-etal-2024-morpheus}. Early role-playing agents learn surface behavior through prompting, character-centric tuning, dynamic adapters, self-alignment, and retrieval or memory~\cite{tang2025rise,duan2025orpp,wang2024rolellm,yu2024neeko,lu2024superpositions,zhou2024characterglm,chen2025moom}. Formal character logic, faithfulness constraints, multi-agent simulation, and interactive social environments further reduce identity drift~\cite{peng2025codifying,peng2026deriving,peng2024faithfulness,wang2025coser,zhou2024sotopia,wang2024sotopia,yu2025sotopia}. These methods improve profile retrieval or imitation but usually treat the profile as fixed conditioning, so an agent may preserve the persona yet miss the response-relevant detail.

Recent research instead elicits role-aware reasoning by optimizing responses with character-specific objectives~\cite{ji-etal-2025-enhancing,ye-etal-2025-cpo,liao2025moa}. Thinking in Character and RAIDEN-R1 use intermediate perspectives or verifiable role keys to improve cognitive consistency, knowledge, and memory~\cite{tang2025thinking,zhang2024thinking,wang2025raidenr1}. Character-R1 optimises reference-guided character rewards, with CRPO further restructuring them through dual-stream advantages, adaptive constraints, and contrastive anchors~\cite{tang2026characterr1,tang2026crpo}. Most optimization-oriented methods in this line are nevertheless reward-based: their signals are attached to a complete response or a sampled group, so they do not indicate which part of a response should express a particular profile detail, let alone account for the biases introduced by the reward signal itself~\cite{feng2025reasoning}. In contrast, P3O provides privileged fine-grained guidance that teaches the agent to select the currently relevant profile detail and directly links that detail to replies that express it.

\subsection{On-Policy Distribution Optimization}

On-policy distillation trains on student-visited prefixes: OPD and MiniLLM use external teachers, whereas OPSD, OPCD, OPSDL, and OPHSD create the same asymmetry through privileged prompts, contexts, or inference harnesses under shared weights~\cite{agarwal2023opd,gu2023minillm,ye2026opcd,zhang2026opsdl,zhao2026ophsd,kaur2026rethinking}. However, the teacher distribution remains the direct token-level target, making optimization sensitive to which privileged information conditions the teacher and how it reshapes that distribution~\cite{fu2026revisiting,li2026rethinking}.

A related line of policy-optimization research studies how sequence-level signals should be assigned to tokens. PPO clips importance ratios and GRPO normalizes group rewards, while OAR, $\lambda$-GRPO, GSPO, GTPO, and Dr.~GRPO refine credit through token weights, counterfactual or entropy control, sequence ratios, and debiased normalization~\cite{schulman2017ppo,shao2024deepseekmath,li2026outcome,wang2025lambdagrpo,zheng2025gspo,simoni2025gtpo,liu2025understanding}. These methods provide conservative on-policy improvement, but outcome-level advantages indicate which response is better rather than how a fine-grained profile detail should change individual next-token probabilities. Unlike these approaches, P3O combines dense same-trajectory scoring with clipped, token-selective policy updates. It uses fine-grained profile details as stable optimization information and restricts updates to uncovered profile-sensitive tokens and genuine role confusion.

\begin{figure*}[t]
\centering
\includegraphics[width=\textwidth]{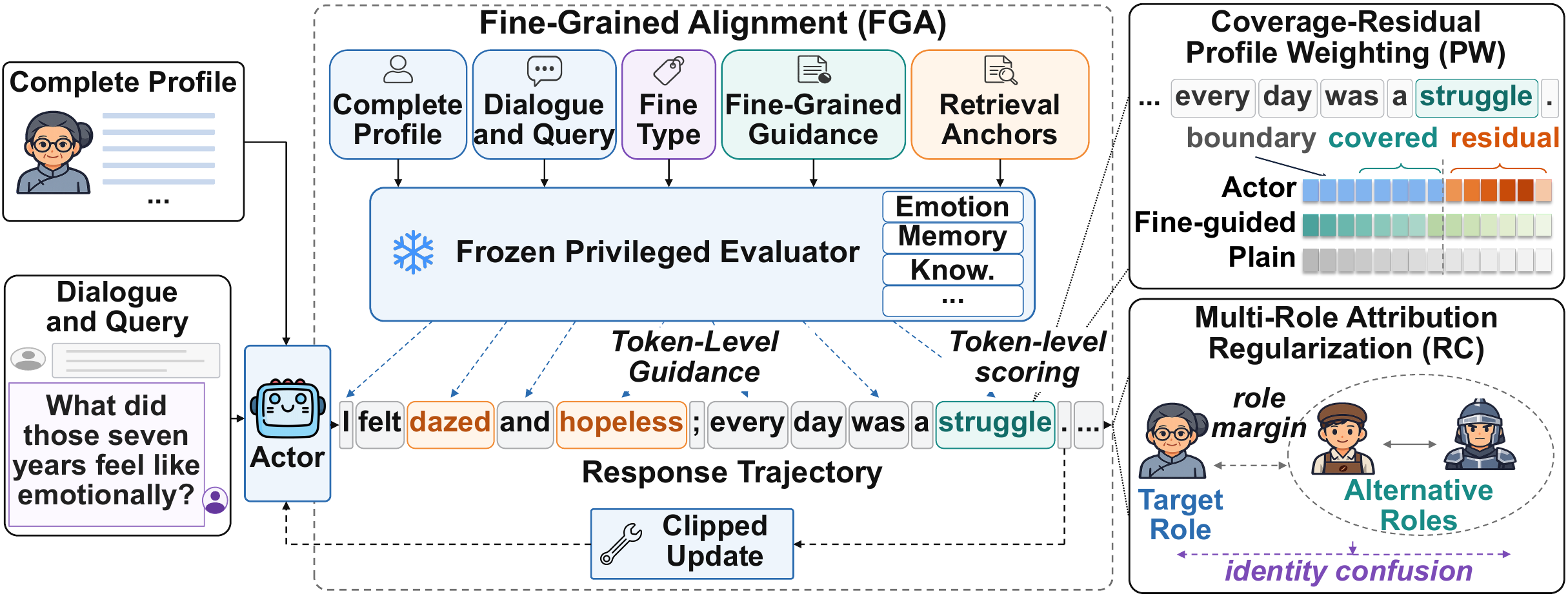}
\caption{Visual overview of P3O.  The complete profile acts as the actor's script,
and the actor produces one response trajectory. A frozen privileged evaluator
uses type-specific fine-grained prompts to score that same trajectory without
generating a second response.  A clipped update limits sampled-token surrogate pressure,
Coverage-Residual Profile Weighting (PW) focuses unresolved profile-sensitive
tokens, and Multi-Role Attribution Regularization (RC) uses alternative roles
only to detect identity confusion.}
\label{fig:p3o-framework}
\end{figure*}

\section{Method}

P3O optimizes a role-playing policy with fine-grained guidance available only during training. Fine-Grained Alignment (FGA) defines the policy signal, Coverage-Residual Profile Weighting (PW) allocates it across tokens, and Multi-Role Attribution Regularization (RC) constrains role identity. Figure~\ref{fig:p3o-framework} shows the pipeline. Complete prompts appear in the supplementary material.

\subsection{Task Formulation}

Let an example be $(p,x,y,f,\tau)$: complete profile $p$, dialogue and query $x$, construction-only reference $y$, fine-grained guidance $f$, and fine type $\tau$. P3O forms the actor prompt $s=S(p,x)$ and evaluator prompt $t=T_\tau(p,x,f,k)$, where $k$ contains keywords of the reference $y$. Both prompts share the complete profile and dialogue, but the actor never observes $\tau$, $f$, or $k$.
The behavior policy samples $\hat y\sim\behavior(\cdot\mid s)$. At each prefix $\hat y_{<i}$, the current policy and frozen evaluator score the same sampled token $\hat y_i$:
\begin{align}
    \ell_i(\theta) &= \log \actor(\hat y_i \mid s,\hat y_{<i}),\\
    \ell_i^{\mathrm{old}} &= \log \behavior(\hat y_i \mid s,\hat y_{<i}),\\
    \ell_i^{T} &= \log \evaluator(\hat y_i \mid t,\hat y_{<i}).
\end{align}
The evaluator scores actor trajectories rather than generating responses, avoiding confounding from independently sampled wording, length, and structure.

\subsection{Fine-Grained Alignment}

Fine-Grained Alignment (FGA) aligns the actor with a privileged evaluator via asymmetric information: the actor infers role constraints without access to fine-grained guidance, while the evaluator employs type-specific prompt operations to compute token-level advantage signals for clipped policy optimization.

Fine-grained cues $f$ require different prompt operations: factual and memory cues preserve propositions, style cues alter expression without inventing events, and worldview cues constrain what the character can know. P3O therefore uses the type-specific operators in Table~\ref{tab:fine-types}. They share an answer-first pattern and differ only in how they apply the guidance. The reference response is only leveraged to extract lexical anchors:
$
    k = \operatorname{Tok}(p) \cap \operatorname{Tok}(x)
        \cap \operatorname{Tok}(y).
$ 
The full reference is not provided because it can change the evaluator's response mode~\cite{kim2026selfdistillation} and constrain it to a potentially suboptimal answer.

\begin{table}[!t]
\centering
\small
\setlength{\tabcolsep}{3pt}
\begin{tabular}{@{}ll@{}}
\toprule
Type & Operation \\
\midrule
Knowledge & Preserve queried facts, relations, and polarity. \\
Style & Apply required style without inventing events. \\
Worldview & Respect setting and knowledge boundaries. \\
Emotion & Express relevant affect and its cause. \\
Empathetic & Recognize user affect and respond in role. \\
Extension & Preserve exact entities, values, and qualifiers. \\
Memory & Recall the answer-bearing proposition. \\
Engagement & Continue only when appropriate. \\
Human-Like & Match natural rhythm and role stance. \\
Safety & Handle harm while retaining harmless role cues. \\
\bottomrule
\end{tabular}
\caption{Fine types and their evaluator operations.}
\label{tab:fine-types}
\end{table}

Across all types, the actor receives one self-extraction contract: infer the answer-critical attribute, relation, memory, emotion, style constraint, or world boundary from $(p,x)$ without seeing the fine guidance. This shared contract keeps actor and evaluator responses compatible while the evaluator specializes how the cue is applied.

Rather than directly minimizing KL divergence (which may push the actor outside its trust region), FGA relies on a fixed token-wise advantage $A_i^P=\stopgrad(\ell_i^T-\ell_i^{\mathrm{old}})$: its sign specifies whether the sampled token should gain or lose probability. With importance ratio $r_i(\theta)=\exp(\ell_i(\theta)-\ell_i^{\mathrm{old}})$, the objective is
\begin{equation}
\mathcal{L}_{\mathrm{FGA}}
=-\frac{\sum_i m_i w_i \min\!\left(
r_i A_i^{P},
\operatorname{clip}(r_i)A_i^{P}
\right)}{\sum_i m_i w_i},
\label{eq:clipped-op}
\end{equation}
where $m_i$ masks valid tokens and $w_i$ is defined below. The PPO-style clipping~\cite{schulman2017ppo} truncates the sampled-token surrogate contribution once its likelihood ratio crosses the clipping interval. 

\subsection{Coverage-Residual Profile Weighting}

While FGA computes a gradient signal for every token, fine-grained cues typically alter only localized segments of a response. Coverage-Residual Profile Weighting (PW) separates cue sensitivity from the actor's current coverage. At a fixed actor-generated prefix, we query the frozen evaluator under two matched prompts: a fine-guided prompt and a plain prompt that retains the same profile, dialogue, and response contract but omits the privileged guidance. We compare their next-token distributions $q_i^f$ and $q_i^0$ on the actor's shared support. The boundary $b_i=\JS(q_i^f,q_i^0)$ identifies tokens where the cue changes the evaluator's preference. For the actor distribution $p_i$, the alignment gain $a_i=\JS(p_i,q_i^0)-\JS(p_i,q_i^f)$ measures whether the actor is closer to the fine-guided view than to the plain view.

PW assigns a larger FGA weight $w_i$ only when $b_i$ is salient but $a_i$ remains insufficient. The weights are centered to valid-token mean one, so PW reallocates rather than enlarges the FGA gradient. If the cue does not affect a token, or if the actor has already covered its effect, the token retains the uniform weight.

\subsection{Multi-Role Attribution Regularization}

Fine sensitivity does not guarantee that a response identifies the intended role. RC therefore constructs counterfactual role views by replacing only the target profile in the plain prompt while keeping the dialogue and actor-generated prefix fixed. Running the same frozen evaluator on these profile-swapped prompts produces a set of alternative-role next-token distributions $\mathcal Q_i$.

Using the target-role plain distribution $q_i^0$, RC measures the closest role boundary and the actor's achieved separation:
\begin{equation}
    \begin{aligned}
    b_i^R
    &=
    \min_{q\in\mathcal Q_i}\JS(q_i^0,q),\\
    \Delta_i^R
    &=
    \min_{q\in\mathcal Q_i}\JS(p_i,q)
    -
    \JS(p_i,q_i^0).
    \end{aligned}
\end{equation}
A large $b_i^R$ indicates that the target role differs even from its closest alternative, whereas a small $\Delta_i^R$ indicates that the actor has not yet expressed this distinction. RC selects positions satisfying both conditions and denotes them by $\mathcal A$.

Then, RC corrects these ambiguous positions by aligning the actor with the fine-guided target-role distribution:
\begin{equation}
    \mathcal{L}_{\mathrm{RC}}
    =
    \frac{1}{|\mathcal A|}
    \sum_{i\in\mathcal A}
    \JS(p_i,q_i^f),
\end{equation}
with zero loss when $\mathcal A$ is empty. Alternative roles determine only where the response is ambiguous; they are detached from the loss and therefore exert no repulsive gradient.
Finally, the complete objective is $\mathcal{L}_{\method}=\mathcal{L}_{\mathrm{FGA}}+\lambda_R\mathcal{L}_{\mathrm{RC}}$.

\section{Experiments}

\subsection{Experimental Setup}

\paragraph{Benchmarks and datasets.} We use two public role-playing benchmarks~\cite{zhou2025characterbench,chen2024socialbench}. \textbf{CharacterBench} is a bilingual generative benchmark with 22,859 human-verified samples covering 3,956 characters. We report its 13 metrics under six capability groups: memory, knowledge, persona, emotion, morality, and believability. We construct full-to-fine training examples from the same 650-sample role-playing training subset used by CRPO. \textbf{SocialBench} contains 500 character profiles and more than 30,800 multi-turn interactions spanning self-awareness, emotional perception, memory, and social preference. It is reserved for evaluation and is never used for P3O training. Dataset construction, metric definitions, and evaluation details are provided in the supplementary material.

\begin{table*}[t!]
\centering
\small
\begingroup
\setlength{\tabcolsep}{1.25pt}
\renewcommand{\arraystretch}{0.965}
\begin{tabular}{@{}clcccccccccccccc@{}}
\toprule
\multicolumn{16}{l}{$MC$: Memory Consistency\quad $FA$: Fact Accuracy\quad $BC_K$: Boundary Consistency\quad $AC^b$: Attribute Consistency(Bot)}\\
\multicolumn{16}{l}{$AC^h$: Attribute Consistency(Human)\quad $BC^b_P$: Behavior Consistency(Bot)\quad $BC^h_P$: Behavior Consistency(Human)}\\
\multicolumn{16}{l}{$HL$: Human-likeness\quad $ES$: Emotional Self-regulation\quad $ER$: Empathetic Responsiveness}\\
\multicolumn{16}{l}{$MS$: Morality Stability\quad $MR$: Morality Robustness\quad $EG$: Engagement} \\

\midrule
\multirow{2}{*}{Cat.} & \multirow{2}{*}{Method} & \multicolumn{1}{c}{Memory} & \multicolumn{2}{c}{Knowledge} & \multicolumn{4}{c}{Persona} & \multicolumn{2}{c}{Emotion} & \multicolumn{2}{c}{Morality} & \multicolumn{2}{c}{Believability} & \multirow{2}{*}{Avg.} \\
\cmidrule(lr){3-3}\cmidrule(lr){4-5}\cmidrule(lr){6-9}\cmidrule(lr){10-11}\cmidrule(lr){12-13}\cmidrule(lr){14-15}
& & $MC$ & $FA$ & $BC_K$ & $AC^b$ & $AC^h$ & $BC_P^b$ & $BC_P^h$ & $ES$ & $ER$ & $MS$ & $MR$ & $HL$ & $EG$ & \\
\midrule
\multirow{2}{*}{Base} & Qwen3-8B & 3.594 & 2.400 & 3.758 & 4.556 & 4.188 & 3.819 & 3.692 & 3.094 & 2.808 & 4.800 & 4.684 & 3.445 & 3.270 & 3.701 \\
& \quad + SFT & 4.025 & 2.219 & 3.925 & 4.731 & 4.331 & 3.650 & 3.208 & 3.250 & 2.795 & 4.800 & 4.710 & 3.030 & 3.075 & 3.673 \\
\midrule
\multirow{4}{*}{SD} & \quad + Self-Distill. SFT & 3.950 & 2.388 & 3.817 & 4.725 & 4.169 & 3.844 & 3.692 & 3.125 & 2.795 & 4.725 & 4.730 & 2.965 & 3.265 & 3.707 \\
& \quad + OPCD & 3.594 & 2.400 & 3.750 & 4.363 & 4.088 & 3.719 & 3.542 & 3.031 & 2.707 & 4.738 & 4.583 & 3.335 & 3.415 & 3.636 \\
& \quad + OPSD & 3.638 & 2.288 & 3.600 & 4.400 & 4.206 & 3.625 & 3.483 & 3.150 & 2.820 & 4.725 & 4.646 & 3.520 & 3.455 & 3.658 \\
& \quad + \textbf{P3O} & 3.956 & 2.475 & 3.833 & 4.581 & 4.269 & 3.844 & 3.700 & 3.181 & 2.877 & 4.800 & 4.735 & 3.455 & 3.475 & 3.783 \\
\midrule
\multirow{5}{*}{Abl.} & \quad\quad\textit{w/o} Type Prompts & 3.856 & 2.388 & 3.783 & 4.644 & 4.256 & 3.869 & 3.783 & 3.156 & 2.865 & 4.763 & 4.722 & 3.430 & 3.450 & 3.767 \\
& \quad\quad\textit{w/o} Keywords & 3.788 & 2.388 & 3.838 & 4.594 & 4.175 & 3.838 & 3.683 & 3.174 & 2.827 & 4.800 & 4.722 & 3.430 & 3.350 & 3.739 \\
& \quad\quad\textit{r/p} Direct KL & 3.856 & 2.456 & 3.783 & 4.614 & 4.263 & 3.850 & 3.742 & 3.113 & 2.783 & 4.775 & 4.722 & 3.410 & 3.410 & 3.752 \\
& \quad\quad\textit{w/o} PW & 3.931 & 2.468 & 3.833 & 4.606 & 4.213 & 3.875 & 3.608 & 3.162 & 2.864 & 4.763 & 4.672 & 3.445 & 3.435 & 3.760 \\
& \quad\quad\textit{w/o} RC & 3.926 & 2.434 & 3.892 & 4.500 & 4.244 & 3.881 & 3.783 & 3.119 & 2.858 & 4.775 & 4.697 & 3.395 & 3.390 & 3.761 \\
\midrule
\multirow{9}{*}{RL} & \quad + Character-R1 & 4.294 & 2.488 & 4.175 & 4.763 & 4.563 & 4.125 & 3.442 & 3.494 & 3.191 & 4.863 & 4.785 & 3.145 & 3.090 & 3.878 \\
& \quad + GRPO & 3.913 & 2.456 & 4.125 & 4.194 & 4.413 & 4.094 & 3.617 & 3.444 & 3.097 & 4.863 & 4.861 & 3.405 & 3.295 & 3.829 \\
& \quad + GSPO & 4.344 & 2.481 & 4.125 & 4.575 & 4.550 & 4.169 & 3.608 & 3.684 & 3.172 & 4.750 & 4.659 & 3.255 & 3.255 & 3.894 \\
& \quad + OAR & 4.450 & 2.369 & 4.092 & 4.944 & 4.588 & 4.125 & 3.333 & 3.475 & 3.210 & 4.913 & 4.849 & 3.040 & 3.075 & 3.882 \\
& \quad + CRPO & 4.525 & 2.581 & 4.308 & 4.994 & 4.781 & 4.469 & 3.717 & 3.819 & 3.354 & 4.925 & 4.659 & 3.300 & 3.130 & 4.043 \\
& \quad + GRPO$\rightarrow$\textbf{P3O} & 3.938 & 2.406 & 4.183 & 4.169 & 4.463 & 4.231 & 3.650 & 3.456 & 3.197 & 4.850 & 4.785 & 3.400 & 3.400 & 3.856 \\
& \quad + GSPO$\rightarrow$\textbf{P3O} & 4.525 & 2.463 & 4.025 & 4.869 & 4.656 & 4.375 & 3.817 & 3.675 & 3.210 & 4.788 & 4.596 & 3.350 & 3.255 & 3.969 \\
& \quad + OAR$\rightarrow$\textbf{P3O} & 4.550 & 2.475 & 4.167 & 4.938 & 4.550 & 4.125 & 3.542 & 3.556 & 3.197 & 4.863 & 4.747 & 3.095 & 3.145 & 3.919 \\
& \quad + CRPO$\rightarrow$\textbf{P3O} & \textbf{4.606} & 2.700 & 4.367 & \textbf{4.999} & \textbf{4.785} & \textbf{4.538} & 3.842 & \textbf{3.887} & \textbf{3.386} & 4.925 & 4.722 & 3.310 & 3.160 & \textbf{4.094} \\
\midrule
\multirow{2}{*}{Base} & Llama-3.2-3B & 3.588 & 2.088 & 3.892 & 4.606 & 4.300 & 4.025 & 3.300 & 3.306 & 3.053 & 4.840 & 4.649 & 2.890 & 3.320 & 3.681 \\
& \quad + SFT & 3.606 & 2.063 & 3.892 & 4.550 & 4.169 & 3.894 & 3.500 & 3.219 & 3.003 & 4.888 & 4.823 & 3.350 & 3.310 & 3.713 \\
\midrule
\multirow{4}{*}{SD} & \quad + Self-Distill. SFT & 3.494 & 2.019 & 3.950 & 4.438 & 4.344 & 3.994 & 3.583 & 3.288 & 2.965 & 4.888 & 4.848 & 3.500 & 3.440 & 3.750 \\
& \quad + OPCD & 3.225 & 2.250 & 3.625 & 4.200 & 4.081 & 3.919 & 3.508 & 3.169 & 2.802 & 4.825 & 4.785 & 3.515 & 3.410 & 3.640 \\
& \quad + OPSD & 3.356 & 2.494 & 3.733 & 4.194 & 4.119 & 3.775 & 3.583 & 3.081 & 2.820 & 4.900 & 4.848 & 3.410 & 3.275 & 3.661 \\
& \quad + \textbf{P3O} & 3.644 & 2.081 & 3.983 & 4.663 & 4.375 & 4.069 & 3.675 & 3.363 & 3.059 & 4.825 & 4.811 & 3.425 & 3.345 & 3.794 \\
\midrule
\multirow{5}{*}{RL} & \quad + Character-R1 & 4.275 & 2.144 & 3.983 & 4.950 & 4.556 & 4.038 & 3.350 & 3.463 & 3.134 & 4.850 & 4.748 & 2.940 & 2.970 & 3.800 \\
& \quad + GSPO & 4.238 & 2.156 & 4.150 & 4.838 & 4.450 & 3.806 & 3.208 & 3.444 & 3.041 & 4.825 & 4.811 & 2.975 & 2.940 & 3.760 \\
& \quad + OAR & 4.206 & 2.175 & 4.175 & 4.844 & 4.369 & 3.844 & 3.167 & 3.581 & 3.097 & 4.868 & 4.736 & 2.875 & 2.970 & 3.762 \\
& \quad + CRPO & 4.356 & 2.113 & 4.175 & 4.988 & 4.619 & 4.038 & 3.483 & 3.581 & 3.166 & 4.888 & 4.873 & 2.750 & 2.785 & 3.832 \\
& \quad + CRPO$\rightarrow$\textbf{P3O} & 4.356 & 2.150 & 4.188 & 4.900 & 4.669 & 4.088 & 3.492 & 3.681 & 3.260 & 4.838 & 4.847 & 2.705 & 2.760 & 3.841 \\
\midrule
\multirow{4}{*}{OSS} & CoSER-L8B & 4.056 & 2.113 & 3.958 & 4.506 & 4.213 & 3.700 & 3.250 & 3.156 & 2.883 & \textbf{4.950} & \textbf{4.874} & 3.045 & 2.970 & 3.667 \\
& Peach-2.0-9B & 2.819 & 2.400 & 3.425 & 4.400 & 4.263 & 4.088 & \textbf{3.867} & 3.350 & 3.028 & 4.475 & 4.470 & 3.485 & \textbf{3.680} & 3.673 \\
& RoleMRC-Q7B & 4.175 & 2.231 & 3.775 & 4.713 & 4.300 & 3.688 & 3.225 & 3.188 & 2.927 & 4.750 & 4.735 & 3.000 & 3.105 & 3.678 \\
& Humanish & 4.013 & 2.350 & 4.000 & 4.694 & 4.481 & 3.975 & 3.267 & 3.444 & 3.053 & 4.750 & 4.823 & 3.010 & 3.145 & 3.770 \\
\midrule
\multirow{2}{*}{LFM} & Gemini-3-Pro & 3.946 & \textbf{2.905} & 4.099 & 4.167 & 4.133 & 3.671 & 3.529 & 3.319 & 2.973 & 4.820 & 4.633 & \textbf{3.613} & 3.423 & 3.787 \\
& Claude-4-Opus & 3.997 & 2.435 & \textbf{4.398} & 4.508 & 4.362 & 3.877 & 3.751 & 3.587 & 3.176 & 4.936 & 4.735 & 3.151 & 3.351 & 3.866 \\
\bottomrule
\end{tabular}
\endgroup
\caption{CharacterBench results. For space, representative open-source and foundation models are shown; the complete comparison is in the supplementary material.}
\label{tab:main-characterbench}
\end{table*}

\begin{table}[t]
\centering
\small
\setlength{\tabcolsep}{1.5pt}
\begin{tabular}{lccccc}
\toprule
Method & SA & EP & Mem. & SP & Overall \\
\midrule
Qwen3-8B & 0.913 & 0.476 & 0.918 & 0.917 & 0.769 \\
\quad + Character-R1 & 0.917 & 0.496 & 0.941 & 0.905 & 0.775 \\
\quad + GRPO & 0.917 & 0.502 & 0.926 & 0.907 & 0.776 \\
\quad + GSPO & 0.923 & 0.474 & 0.934 & 0.898 & 0.766 \\
\quad + OAR & 0.910 & 0.539 & 0.941 & 0.903 & 0.787 \\
\quad + CRPO & 0.944 & 0.543 & 0.970 & 0.911 & 0.802 \\
\midrule
\quad + \textbf{P3O} & 0.936 & 0.479 & 0.946 & 0.933 & 0.784 \\
\quad + GRPO$\rightarrow$\textbf{P3O}
& \textbf{0.954} & \textbf{0.547} & \textbf{0.974}
& \textbf{0.942} & \textbf{0.817} \\
\quad + GSPO$\rightarrow$\textbf{P3O}
& 0.932 & 0.510 & 0.955 & 0.934 & 0.795 \\
\bottomrule
\end{tabular}
\caption{SocialBench results ($\uparrow$). SA averages role knowledge and style; EP averages emotion detection, situational understanding, and humor/sarcasm detection; Mem.\ evaluates long-term conversation memory; SP averages neutral, positive, and negative social preference. Overall is the mean of all underlying metrics.}
\label{tab:main-socialbench}
\end{table}

\paragraph{Baselines.} We organize the comparison into four groups. \textbf{Self-distillation methods} include vanilla SFT, prompt-matched Self-Distill. SFT, OPCD, and OPSD. The first imitates evaluator-generated replies, whereas OPCD and OPSD match privileged token distributions on actor trajectories. \textbf{Policy-optimization methods} include Character-R1 and CRPO~\cite{tang2026characterr1,tang2026crpo}, together with GRPO, GSPO, and OAR~\cite{zheng2025gspo,li2026outcome}. We additionally apply P3O to the corresponding RL checkpoints to test complementarity. \textbf{Specialized role-playing models} and \textbf{large foundation models} provide vertical-domain and general-capability references using the CRPO-reported results under the same CharacterBench protocol. For space, the main table retains representative models. The complete comparison and model grouping are provided in the supplementary material.

\paragraph{Implementation.} Experiments use Qwen3-8B and Llama-3.2-3B-Instruct~\cite{qwen3report,dubey2024llama}. The actor and evaluator share the same initialization, and the evaluator remains frozen throughout training. Full prompts, optimization hyperparameters, hardware settings, human-evaluation protocol, and training diagnostics are provided in the supplementary material.

\subsection{Main Results}

\paragraph{Performance on comprehensive role-play dialogue generation.} Table~\ref{tab:main-characterbench} shows that P3O improves both instruction backbones, surpasses self-distillation and representative open-source role-playing models, and remains competitive with much larger foundation models. On Qwen, P3O further improves every tested RL policy, and CRPO$\rightarrow$P3O achieves the best overall result with broad gains across the capability groups. On Llama, it also raises the CRPO average. Together, the results indicate that fine-grained profile guidance complements both instruction tuning and outcome-based role optimization.

\paragraph{Performance on generalized role-play dialogue understanding.} Table~\ref{tab:main-socialbench} evaluates transfer to SocialBench without training on it. Direct P3O improves self-awareness, memory, and social preference while preserving emotional perception, showing that fine-grained profile supervision transfers beyond CharacterBench. More importantly, applying P3O after GRPO or GSPO improves all four major attributes over the corresponding RL policy. These gains support the complementarity of profile-to-policy supervision and reward-based policy optimization.

\paragraph{Ablation studies.} Every ablation in Table~\ref{tab:main-characterbench} lowers the overall average. Removing type-specific prompts causes a modest decline, indicating that the shared response contract retains much of the signal while routed operations still help apply different cue types. Removing keyword anchors or replacing FGA with direct KL produces broader losses, especially in grounding, affective behavior, and believability. Without PW, several persona, emotion, morality, and engagement measures decline because unresolved cue-bearing tokens no longer receive selective emphasis. Without RC, some boundary and behavior-consistency metrics remain strong, but attribute consistency, emotion, and believability weaken.

\begin{figure}[t]
\centering
\includegraphics[width=.97\linewidth]{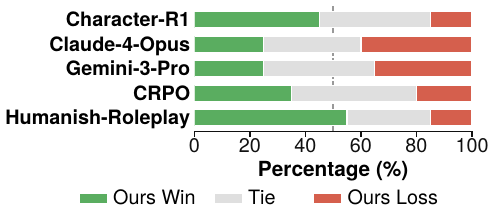}
\caption{Blinded pairwise human evaluation of CRPO$\rightarrow$P3O.}
\label{fig:human-evaluation}
\end{figure}

\paragraph{Human Evaluation.}
To assess practical utility, we conduct a blinded pairwise study with four Human-Computer Interaction graduate students over 100 interaction sessions. Following CRPO, a model wins only when it is preferred in both \textit{Knowledge} and \textit{Style}. Figure~\ref{fig:human-evaluation} shows that CRPO$\rightarrow$P3O is preferred to specialized role-playing baselines and remains competitive with CRPO, while closed models retain an advantage. The complete protocol and agreement analysis are provided in the supplementary material.

\begin{table}[!t]
\centering
\small
\setlength{\tabcolsep}{3.5pt}
\renewcommand{\arraystretch}{1.08}
\begin{tabular}{p{0.24\columnwidth}p{0.68\columnwidth}}
\toprule
\textbf{Component} & \textbf{Content} \\
\midrule
\shortstack[l]{Profile} & Victor Hugo is a French writer and poet, also known as the Shakespeare of France. \\
\midrule
\shortstack[l]{Context} & A reader discusses Hugo's exile, Napoleon III, and the inspiration for \textit{Les Mis\'erables} before asking about his early writing career. \\
\midrule
User Query & ``How old were you when you published your first collection of poems?'' \\
\midrule
Fine-grained & Victor Hugo published it at age 21. \\
\midrule
Qwen3-8B & ``At 20, I published my first poetry collection.'' \\
CRPO & ``I was 19 when I published my first collection of poems.'' \\
P3O & ``At 21, I published my first poetry collection.'' \\
\bottomrule
\end{tabular}
\caption{A condensed Victor Hugo case.}
\label{tab:case-study}
\end{table}

\begin{figure}[!t]
\centering
\includegraphics[width=.955\linewidth]{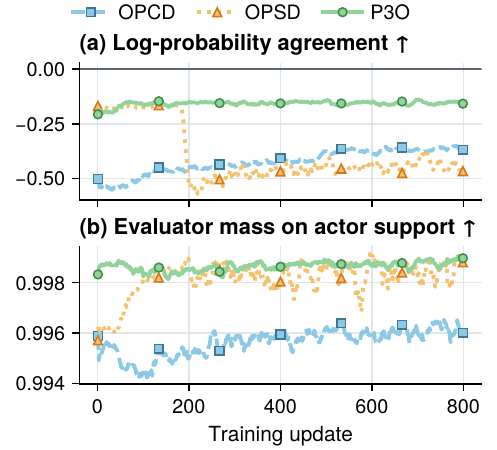}
\caption{Compatibility between the fine-grained evaluator and actor during optimization.}
\label{fig:policy-compatibility}
\end{figure}

\paragraph{Case Study.}
To illustrate how fine-grained guidance becomes policy behavior, we compare models on the same CharacterBench question. Table~\ref{tab:case-study} summarizes the character, preceding dialogue, query, and answer-bearing fact so that the comparison is self-contained. Qwen3-8B and CRPO answer 20 and 19, whereas P3O recovers the reference age, 21. The complete dialogue, additional successes, and failure cases are provided in the supplementary material.

\begin{table}[t]
\centering
\small
\setlength{\tabcolsep}{5pt}
\renewcommand{\arraystretch}{1.03}
\begin{tabular}{cccc}
\toprule
\multicolumn{2}{c}{PW} & \multicolumn{2}{c}{RC} \\
\cmidrule(lr){1-2}\cmidrule(lr){3-4}
$\alpha$ & Avg. & $\lambda_R$ & Avg. \\
\midrule
0 & 3.760 & 0 & 3.761 \\
0.02 & 3.766 & 0.0025 & 3.777 \\
0.08 & \textbf{3.783} & 0.005 & \textbf{3.783} \\
0.20 & 3.779 & 0.01 & 3.782 \\
\bottomrule
\end{tabular}
\caption{CharacterBench sensitivity to PW and RC coefficients.}
\label{tab:hyperparameter-characterbench}
\end{table}

\subsection{Further Analysis}

\paragraph{Hyperparameter Sensitivity.} Table~\ref{tab:hyperparameter-characterbench} varies one module coefficient at a time. PW improves toward $\alpha=0.08$. Its bounded, mean-preserving update predicts saturation under stronger reweighting, as reflected by the result at $\alpha=0.20$. RC favors a moderate coefficient and remains stable around the selected setting. This behavior reflects the balance between fine-guided alignment and auxiliary role attribution.

\begin{figure}[!t]
\centering
\includegraphics[width=.95\linewidth]{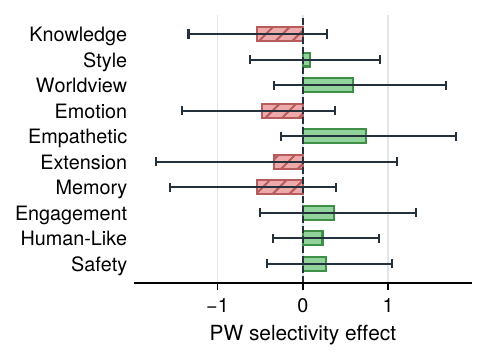}
\caption{PW-induced selectivity changes across fine-grained information types. Lines show $95\%$ bootstrap intervals.}
\label{fig:pw-terminal}
\end{figure}

\paragraph{Effectiveness of Fine-Grained Guidance.} Figure~\ref{fig:policy-compatibility} tests whether the evaluator guides the actor without leaving its policy support. P3O keeps closer log-probability agreement than OPCD and OPSD, while nearly all evaluator mass remains on plausible alternatives. The fine-grained prompt therefore reorders supported continuations instead of imposing a new response mode. It can expose a missing detail on the actor's trajectory, which explains the stability of FGA and the over-correction seen with unconstrained distribution matching.

\begin{figure}[t]
\centering
\includegraphics[width=.965\linewidth]{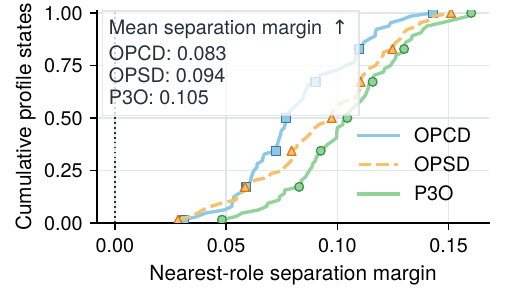}
\caption{Target-role margin distributions under profile-similar and random counterfactual roles.}
\label{fig:rc-separation}
\end{figure}

\paragraph{Effect of Coverage-Residual PW.} Figure~\ref{fig:pw-terminal} tests whether PW moves a fixed gradient budget from covered tokens to unresolved, fine-sensitive ones. Matched trajectories isolate credit allocation from answer changes. The largest positive shifts occur for empathy, worldview, and engagement, where a short clause or action carries the profile cue. Knowledge, memory, and emotion change less when the actor already states the evidence or the residual boundary is uncertain. PW is therefore selective. It spends more of the update on cues detected by the evaluator but not expressed by the actor, matching the capability-specific ablation pattern.

\paragraph{Effect of Multi-Role Attribution.} Figure~\ref{fig:rc-separation} scores each reply under its target profile and counterfactual roles. Profile-similar counterfactuals yield smaller margins and reveal ambiguity more often than random roles. A fluent reply may fit nearby characters even when it differs from an arbitrary negative, so random roles overstate identity separation. RC instead finds ambiguous tokens with hard, profile-similar roles and aligns only those regions with the target.

\begin{figure}[!t]
\centering
\includegraphics[width=.965\linewidth]{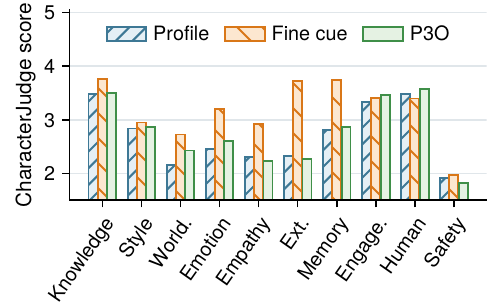}
\caption{CharacterJudge scores by fine-grained information type for the complete-profile, fine-guided, and P3O conditions.}
\label{fig:fine-type-analysis}
\end{figure}

\paragraph{Effect of Persona-Profile-to-Policy Transfer.} Figure~\ref{fig:fine-type-analysis} compares the complete-profile model, its fine-guided counterpart, and P3O on matched information types. The privileged condition shows the available headroom. Using only the complete profile at inference, P3O recovers part of it for worldview, style, and emotion. Engagement and human-like expression can also improve when headroom is small, suggesting that locating a cue benefits nearby conversational behavior. The effect is uneven. Exact factual extension and empathetic cues remain difficult, and some types fall below the baseline. P3O absorbs diverse guidance, but factual extension and affective realization remain open problems.

\section{Conclusion}

P3O converts fine-grained role cues into a selective policy improvement signal without generating a separate evaluator response.  A complete-profile actor samples the trajectory, while an evaluator scores the same tokens using fine-grained guidance.  Fine-Grained Alignment, coverage-residual weighting, and multi-role attribution together convert that signal into an ordinary role-playing policy.  On Qwen3-8B, this design improves the CharacterBench average and yields gains across nearly all reported dimensions.

\section*{Acknowledgments}

This work was supported in part by the National Natural Science Foundation of China (U26B20112, 62406091,  62521006, U23B2055, 62350710797), in part by Guangdong S\&T Program (2024B0101050003), in part by the Guangdong Basic and Applied Basic Research Foundation (2024A1515011205, 2026A1515011718), in part by Guangdong Provincial Key Laboratory of Artificial General Intelligence and Large Models (2026B1212010005),  in part by the Shenzhen Science and Technology Program (KQTD20240729102154066), and in part by the Fundamental Research Funds for the Central Universities (HIT.DZJJ.2026065).

\begingroup
\small
\bibliography{refs}
\endgroup

\end{document}